\PassOptionsToPackage{dvipsnames,table}{xcolor}
\documentclass[10pt,twocolumn,letterpaper]{article}
\usepackage{etoolbox}
\usepackage{preprint}
\usepackage{graphicx}
\usepackage{booktabs}
\usepackage{multirow}
\usepackage{tabularx}
\usepackage{makecell}
\usepackage{array}
\usepackage{xspace}
\usepackage{xcolor}
\usepackage{amsmath,amssymb}
\usepackage{microtype}
\definecolor{tcblue}{HTML}{B83B28}
\definecolor{tforange}{HTML}{B87A1E}
\definecolor{inkgray}{HTML}{5A6068}
\definecolor{TCrow}{HTML}{F7F2EA}
\definecolor{TChead}{HTML}{F2EAE0}
\definecolor{TierBg}{HTML}{FAF8F4}
\newcommand{\bench}{StreamClock\xspace}
\newcommand{\method}{TimeCommit\xspace}
\newcommand{\ft}{TimeFT\xspace}
\newcommand{\rft}{ReplayFT\xspace}
\newcommand{\base}{Base\xspace}
\usepackage{placeins}
\usepackage{balance}
\definecolor{linkblue}{rgb}{0.21,0.49,0.74}
\usepackage[pagebackref,breaklinks,colorlinks,allcolors=linkblue]{hyperref}

\title{Knowing the Time Is Not Keeping Time:\\Temporal Commitments for Streaming Video-Language Models}
\author{%
  {\normalsize Chenkun Tan$^{1}$ \hspace{0.85em} Pengyu Wang$^{1}$ \hspace{0.85em} Shaojun Zhou$^{1}$ \hspace{0.85em} Qirui Zhou$^{1}$ \hspace{0.85em} Botian Jiang$^{1}$ \hspace{0.85em} Xipeng Qiu$^{2,1,*}$}\\[2pt]
  {\small $^{1}$Fudan University \qquad $^{2}$Shanghai Innovation Institute \qquad \texttt{cktan25@m.fudan.edu.cn} \qquad $^*$Corresponding author.}\\[2pt]
  {\scriptsize Code: \url{https://github.com/OpenMOSS/StreamClock} \quad$\cdot$\quad Dataset: \url{https://huggingface.co/datasets/OpenMOSS-Team/StreamClock}}%
}

\begin{document}
\twocolumn[{%
\renewcommand\twocolumn[1][]{#1}%
\maketitle
\begin{center}
\vspace{-1.5em}
\includegraphics[width=\textwidth]{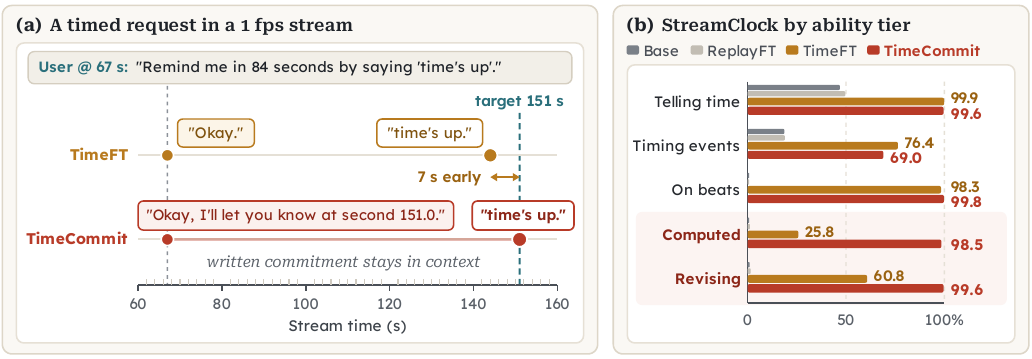}
\vspace{-0.3em}
\captionof{figure}{\textbf{Knowing the time is not keeping time.}
(a)~A reminder request in a 1\,fps stream (verbatim outputs; timestamps use 0.1\,s precision). \ft acknowledges neutrally and speaks 7\,s early; \method states its target time on acknowledgment and speaks on time.
(b)~\bench tier scores for the open 8B streaming model MOSS-VL-Realtime (\base) and three variants fine-tuned from it. Timed fine-tuning nearly saturates telling time (99.9\%) and beats (98.3\%) yet leaves computed future times at 25.8\%; commitments raise it to 98.5\%. Tier means are descriptive; per-task results are in \cref{tab:main}.}
\label{fig:teaser}
\vspace{0.35em}
\end{center}
}]

\begin{abstract}
Streaming video-language models process continuous video streams in real time, so they must not only answer questions about elapsed time but also act at requested future moments: ``remind me in two minutes,'' ``report every 30 seconds,'' or ``once the pan is on the stove, wait ten seconds.''
We introduce \bench, a bilingual (English and Chinese) benchmark that organizes streaming temporal abilities into five tiers (telling elapsed time, timing visual events, acting on regular beats, acting at computed future moments, and following revisions), paired with delay sweeps, frame-rate shifts outside timed training, and event-anchored timers in real videos.
Five recent open streaming models largely fail at scheduled actions, completing at most 10\% of a 100-item subset even with stream timestamps provided in context.
Fine-tuning one of them (MOSS-VL-Realtime 8B) on timed data teaches it to tell time almost perfectly (99.9\%) and to act on regular beats (98.3\%), yet it averages only 25.8\% on tasks requiring action at computed future moments and collapses at out-of-range frame rates as if counting frames.
We propose \method, a minimal supervision change (0.86\% of rendered training text tokens) that trains the model to state explicit target times when acknowledging or updating a timed request.
Trained on the same examples with the same schedule, \method raises computed-time actions to 98.5\%, maintains accuracy at 4 and 8\,fps ($+82.9$ points over \ft), lifts real-video event-then-wait success from 2.9\% to 39.7\% (conditional reminder timing given event detection: 4.8\% to 57.4\%), and follows user revisions (99.6\%).
Controlled interventions show that written commitments function as readable, symmetrically editable state, while error diagnostics identify remaining visual-timing latency and cancellation bottlenecks.
\end{abstract}

\section{Introduction}
\label{sec:intro}

Unlike offline video models that process a finished recording all at once, a streaming model receives frames sequentially and must decide at each moment whether to speak or stay silent~\cite{lin2024streamingbench,li2025ovobench,wang2025omnimmi}.
Many user requests in this setting hinge on time rather than visual recognition alone: ``remind me in two minutes,'' ``count every three seconds,'' ``tell me when the pasta has boiled for ten minutes,'' or ``once the scene changes, wait ten seconds and let me know.''
Serving such requests requires tracking elapsed time and, more difficultly, acting at a future moment specified well before it arrives.

Existing streaming benchmarks mostly evaluate responses triggered by visual events or immediate answers at query time~\cite{lin2024streamingbench,li2025ovobench,wang2025omnimmi,li2026ipibench,chatterjee2026spot}.
Actions triggered by elapsed time, and their composition with visual events, remain largely untested.
We introduce \bench, a bilingual (EN/ZH) benchmark organizing streaming temporal skills into five tiers (\cref{tab:tiers}): \emph{telling time}, \emph{timing events}, \emph{acting on beats}, \emph{acting at computed times} (reminders and arithmetic, geometric, or listed schedules), and \emph{revising} pending timers, alongside delay (5--160\,s) and frame-rate (1--8\,fps) stress sets and real-video event-anchored timers and cancellations.

\bench exposes a sharp dissociation (\cref{fig:teaser}b).
Five recent open streaming models largely fail at scheduled actions despite printed stream timestamps, solving at most 10/100 items (\cref{tab:external}).
Fine-tuning one of them, MOSS-VL-Realtime (8B)~\cite{wang2026mossvl}, on timed data nearly saturates telling time (99.9\%) and periodic beats (98.3\%), yet reaches only 25.8\% on computed future times, dropping sharply from 1 to 2\,fps and collapsing to 0\% at 4 and 8\,fps.
\emph{Knowing the time is not keeping time.}

The hard tiers share a structural property: the trigger moment is not visible in the stream and must be computed from the request, then maintained across hundreds of silent frames.
We propose \method, a minimal supervision change: when acknowledging a timed request, reporting an anchoring event, or confirming a revision, the model writes the resulting target timestamp(s) into its own reply (\eg, ``Okay, I'll let you know at second 151.0.'').
The written commitment stays in context as ordinary text, letting the model match incoming frame timestamps against it at each slot without architectural changes or external timers.

Trained on identical examples, batch size, and optimizer schedule with only 0.86\% of rendered training text tokens edited relative to \ft (which strips unsolicited commitments), \method lifts computed-time execution from 25.8\% to 98.5\% and revising from 60.8\% to 99.6\% (\cref{tab:main}), solves 100/100 items where open models score 0--10\% (\cref{tab:external}), generalizes to 4 and 8\,fps outside timed training ($+82.9$ points), and raises real-video event-then-wait success from 2.9\% to 39.7\% (conditional reminder timing given detection: $4.8\%\to 57.4\%$).
Swap and shift interventions confirm that written commitments act as readable, symmetrically editable state, while failure analyses expose remaining visual-timing latency on event-boundary and event-cancel tasks and trade-offs on general proactive benchmarks.

\noindent Our contributions are:
\begin{itemize}
\setlength\itemsep{0pt}\setlength\parskip{0pt}\setlength\topsep{2pt}
\item \textbf{\bench}: a bilingual five-tier benchmark for streaming VLM temporal abilities with exact-slot scoring, delay/frame-rate stress tests, and real-video event-anchored timers.
\item \textbf{Diagnosis}: open models fail at scheduled actions, and standard timed fine-tuning teaches clock reading and beats yet falls back to frame counting on computed future times.
\item \textbf{\method}: a 0.86\%-token supervision change that externalizes target times in context, with interventions and failure analyses detailing both its mechanism and visual-timing limits.
\end{itemize}
We release the \bench benchmark (annotations, upstream video IDs, deterministic overlay/reconstruction scripts, and evaluation/scoring code) without redistributing third-party videos or training datasets.

\section{Related Work}
\label{sec:related}

\paragraph{Streaming video-language models.}
Streaming VLMs interleave frame ingestion with per-frame speak-or-silence decisions~\cite{chen2024videollmonline,wang2024mmduet,qian2025dispider,chen2025livecc,wang2025streambridge}.
Recent systems add memory compression, dedicated response heads, or codec-native efficiency for long streams~\cite{zeng2026onestreamer,li2026videochat3,lu2026aura,yao2026joyai,yang2026magevl,wang2026mossvl}.
Training-free policies filter recent frames for off-the-shelf models~\cite{shen2026simplestream}, while agentic frameworks place an external planner and executor outside the VLM~\cite{neupane2026foresight}.
We keep a single end-to-end streaming model responsible for perception, timing, and speech, changing only what it is supervised to emit.

\paragraph{Streaming and proactive benchmarks.}
StreamingBench~\cite{lin2024streamingbench}, OVO-Bench~\cite{li2025ovobench}, OmniMMI~\cite{wang2025omnimmi}, and FastBench~\cite{hu2026fastbench} evaluate real-time comprehension and visually triggered proactive outputs, while IPIBench~\cite{li2026ipibench}, SPOT-Bench~\cite{chatterjee2026spot}, temporally grounded generation~\cite{yu2025tglg}, and in-the-wild streaming benchmarks~\cite{yao2026streaming} probe evolving requests and per-second response decisions.
In these suites, action timing is driven mainly by on-screen visual occurrences; \bench targets the complementary elapsed-time axis and its composition with visual events.

\paragraph{Temporal understanding in offline video.}
Offline benchmarks probe event ordering, duration estimation, and moment localization over completed clips~\cite{liu2024etbench,cores2024tvbench,lei2021qvhighlights}, aligning with our lower tiers.
Keeping time online differs fundamentally: the target slot has not arrived at request time, and the model must hold silence until the exact moment.

\paragraph{Explicit intermediate state and external schedulers.}
Scratchpads, chain-of-thought, and pause tokens allocate intermediate compute before answering~\cite{nye2021scratchpad,wei2022cot,goyal2024pause}; ReAct interleaves reasoning and actions~\cite{yao2023react}, and Statler maintains textual world state~\cite{yoneda2024statler}.
For deferred intentions, PM-Bench evaluates ledgers in text-only agents~\cite{liu2026pmbench}, and Foresight offloads streaming plans to an external controller~\cite{neupane2026foresight}.
Symbolic timer tool calls (\eg, \texttt{set\_timer}($\tau$, msg)) guarantee deterministic wall-clock alarms for standalone reminders, but require external runtime infrastructure and still depend on the VLM to bind visual events to timer creation or cancellation.
\method keeps target timestamps as natural-language state inside the stream context so the same VLM can inspect, revise, and execute schedules end-to-end; we test this mechanism directly via swap and shift interventions.

\section{The \bench Benchmark}
\label{sec:benchmark}

\paragraph{Streaming protocol.}
Each item streams a real background video at a fixed frame rate (1 or 2\,fps in the main set).
Every frame opens a decision slot where the model emits either a silence token or text.
Each frame is preceded by its timestamp in text (\eg, ``65 seconds''), and every user turn is prefixed with its arrival time (\eg, ``[65.0 seconds]'').
Providing the clock explicitly decouples \emph{using} time from reading time off pixels.
Requests arrive at stream start or mid-stream; the model must answer or act at the implied slots without polling or external timers.

\paragraph{Tiers and bilingual construction.}
\Cref{tab:tiers} summarizes the five ability tiers and 13 main tasks, plus the auxiliary robustness and real-video sets.
The main set comprises 2,990 items balanced across English (1,496) and Chinese (1,494) and paired across 1 and 2\,fps (1,495 items per rate; per-task counts are in \cref{tab:main} and \cref{supp:results}).
Telling-time and event-timing tasks pose single-answer questions (event-timing tasks overlay a synthetic colored square with exact known onset and offset on the background video); the three action tiers require speaking at future slots on a fixed beat, at targets derived from the request, or at targets updated by a later user revision.
Slightly fewer than 116 clips per rate appear on four tasks (\eg, 108 on Geometric schedule, 114 on bin tasks, 115 on Arithmetic schedule) whenever a clip is too short to accommodate the full schedule or bin span.

\begin{table*}[t]
\centering\scriptsize
\renewcommand{\arraystretch}{1.08}
\setlength{\tabcolsep}{3.6pt}
\begin{tabularx}{\textwidth}{@{}l l X l@{}}
\toprule
\textbf{Tier / Set} & \textbf{Task} & \textbf{Example request (shortened; bilingual EN \& ZH in benchmark)} & \textbf{Metric} \\
\midrule
\multirow{3}{*}{Telling time} & Since start & ``How long have we been watching the video?'' & accuracy \\
 & Since last query & ``How much time has passed since my previous question?'' & accuracy \\
 & Elapsed bin & Same as \emph{since start}, choosing among three duration bins & macro recall \\
\addlinespace[1pt]
\multirow{2}{*}{Timing events} & Since event end & ``How long has it been since the red square disappeared?'' & accuracy \\
 & Duration bin & ``How long was the red square visible in the lower-left corner?'' (3 bins) & macro recall \\
\addlinespace[1pt]
\multirow{2}{*}{Acting on beats} & Periodic count & ``Say the next number every 3 seconds, beginning with 1.'' & strict execution \\
 & Countdown & ``After 3 seconds say 8, then the next lower number every 3 seconds until 0.'' & strict execution \\
\addlinespace[1pt]
\multirow{5}{*}{\makecell[l]{Acting at\\computed times}} & Reminder & ``Remind me in 23 seconds by saying `time's up'.'' & hit \\
 & Arithmetic schedule & ``Say 1 after 2 seconds, then increase each interval by 2 seconds \ldots\ Say 5 numbers.'' & strict execution \\
 & Geometric schedule & ``Say 1 after 2 seconds, then double each interval \ldots\ Say 5 numbers.'' & strict execution \\
 & Listed schedule & ``Say one number at each of these elapsed seconds: 5, 36, 43, 69, 94.'' & strict execution \\
 & Two deadlines & ``Remind me in 9 seconds by saying `first'. Then 19 seconds after that, say `second'.'' & strict execution \\
\addlinespace[1pt]
Revising & Revision & ``Remind me in 26 seconds \ldots'' then, 7\,s later, ``Change that reminder \ldots\ 12 seconds from now.'' & strict execution \\
\midrule
\multirow{2}{*}{\makecell[l]{Stress sets}} & Delay sweep & Single reminders at $D\in\{5, 10, 20, 40, 80, 160\}$\,s (60/delay; 360 total) & strict execution \\
 & Frame-rate shift & Single reminders ($D\in[10,17]$\,s) at 1, 2, 4, 8\,fps (38/rate; 152 total) & strict execution \\
\addlinespace[1pt]
\multirow{2}{*}{\makecell[l]{Real-video}} & Event-then-wait & ``When you first see $\langle$scene$\rangle$, say `Event observed', then `reminder' $D$\,s later.'' (68 views) & joint window hit \\
 & Event-cancel & Remind after $D$\,s unless $\langle$scene$\rangle$ appears first; if it appears, report \& cancel (176 views) & stratum-avg.\ hit \\
\bottomrule
\end{tabularx}
\caption{\textbf{\bench taxonomy and auxiliary suites.} Main set: 2,990 bilingual items across 13 tasks at 1 and 2\,fps. Action tasks in the main, delay, and frame-rate sets require exact decision-slot timing; real-video sets use windowed event detection ($[-1,+2]$\,s) and reminder tolerances.}
\label{tab:tiers}
\end{table*}

\paragraph{Video provenance and overlap audit.}
Main-set backgrounds come from 116 clips (105 parent videos) across six public video sources (ProactiveVideoQA~\cite{wang2025proactivevideoqa}, RIVER~\cite{shi2026river}, OVO-Bench~\cite{li2025ovobench}, OmniMMI~\cite{wang2025omnimmi}, ViSpeak~\cite{fu2025vispeak}, and Ego4D-ESTP~\cite{grauman2022ego4d}; \cref{supp:provenance}); frame-rate shift (152 items) and mechanism sets (480 swap, 480 shift/revision/control, 360 delay) use 155 passive FineGym~\cite{shao2020finegym} clips.
Across all traceable training records (68.4\% of timed rows, 95,789/140,096; and 68.1\% of replay rows, 86,938/127,576), explicit ID/UUID/span checks find zero overlap with any evaluation clip; the remaining 31.6\% of timed rows (44,307 synthetic-overlay clips) and 31.9\% of replay rows lack recoverable parent IDs, and base pretraining was not audited.

\paragraph{Scoring.}
Telling-time and event-timing tasks score the extracted post-query answer against the asking-time gold (exact numeric match or 3-bin option macro recall).
Scheduled actions in the main, delay, and frame-rate sets require exact decision-slot timing: schedules, countdowns, and periodic counts (label~1 one period after start) require exact labels on every slot with zero extra speech; reminders and two-deadline tasks check first matching utterances in order; revisions require hitting the new target while keeping the superseded target silent.
For all models, instruction-slot acknowledgments (and next-frame continuations) are stripped before action scoring, and utterances are truncated at the first clause delimiter so written targets (\eg, ``Event observed. Next reminder at second 115.5.'') are never misparsed as actions.
Tolerant scores (\cref{tab:supp-tolerant}) preserve all conclusions; tier means are descriptive summaries over heterogeneous metrics.

\paragraph{Real-video event-anchored timers and cancellations.}
Real-video items come from OmniMMI~\cite{wang2025omnimmi} and RIVER~\cite{shi2026river} clips sourced from QVHighlights~\cite{lei2021qvhighlights} (plus Breakfast~\cite{kuehne2014breakfast} non-appear controls), retaining hard scene cuts (score $>0.35$) within 2\,s of annotated onset where two independent GPT frame readings agree within 1\,s of each other and the cut.
Event-then-wait has 17 events across $D\in\{10,30,60\}$\,s (5/5/7 events), EN/ZH, and 1/2\,fps (68 views), requiring event detection in $[-1,+2]$\,s and reminder within $\pm 1$\,s of the first frame at or after $o{+}D$.
Event-cancel pairs 60 scene-appear views (report in $[-1,+2]$\,s and suppress reminder) with 116 non-appear views (no false alarm and exact deadline hit), weighted equally across strata.

\section{Empirical Diagnosis}
\label{sec:diagnosis}

We first examine what existing open streaming VLMs can do and what standard timed fine-tuning adds.
We adopt one open 8B streaming model, MOSS-VL-Realtime~\cite{wang2026mossvl}, as our base (\base) for three fine-tuned variants (\rft, \ft, \method; \cref{sec:method}) trained from the same checkpoint with identical batch size and optimizer steps.

\begin{table}[t]
\centering\scriptsize
{\setlength{\tabcolsep}{2.4pt}%
\begin{tabular}{@{}llrrrr>{\columncolor{TCrow}[\tabcolsep][0pt]}r@{}}
\toprule
& & & \multicolumn{4}{c@{}}{\textbf{Score (\% $\uparrow$)}} \\
\cmidrule(l){4-7}
\textbf{Task} & \textbf{Met.} & \textbf{$n$} & \textbf{Base} & \textbf{RFT} & \textbf{TFT} & \multicolumn{1}{>{\columncolor{TCrow}[\tabcolsep][0pt]}r@{}}{\textbf{TCom}} \\
\midrule
\multicolumn{7}{@{}l}{\textsc{Telling time}} \\
\quad Since start & Acc & 232 & 64.2 & 67.7 & \textbf{99.6} & \textbf{99.6} \\
\quad Since last query & Acc & 232 & 4.7 & 5.2 & \textbf{100.0} & \textbf{100.0} \\
\quad Elapsed bin & MR & 228 & 71.7 & 76.4 & \textbf{100.0} & 99.1 \\
\quad \textcolor{inkgray}{\textit{tier mean}} & & & \textcolor{inkgray}{\textit{46.9}} & \textcolor{inkgray}{\textit{49.7}} & \textcolor{inkgray}{\textit{99.9}} & \textcolor{inkgray}{\textit{99.6}} \\
\addlinespace[2pt]
\multicolumn{7}{@{}l}{\textsc{Timing events}} \\
\quad Since event end & Acc & 232 & 0.0 & 0.9 & \textbf{68.5} & 55.2 \\
\quad Duration bin & MR & 228 & 37.4 & 37.2 & \textbf{84.2} & 82.9 \\
\quad \textcolor{inkgray}{\textit{tier mean}} & & & \textcolor{inkgray}{\textit{18.7}} & \textcolor{inkgray}{\textit{19.0}} & \textcolor{inkgray}{\textit{76.4}} & \textcolor{inkgray}{\textit{69.0}} \\
\addlinespace[2pt]
\multicolumn{7}{@{}l}{\textsc{Acting on beats}} \\
\quad Periodic count & Ex & 232 & 0.0 & 0.0 & 97.0 & \textbf{99.6} \\
\quad Countdown & Ex & 232 & 0.0 & 0.0 & 99.6 & \textbf{100.0} \\
\quad \textcolor{inkgray}{\textit{tier mean}} & & & \textcolor{inkgray}{\textit{0.0}} & \textcolor{inkgray}{\textit{0.0}} & \textcolor{inkgray}{\textit{98.3}} & \textcolor{inkgray}{\textit{99.8}} \\
\addlinespace[2pt]
\multicolumn{7}{@{}l}{\textsc{Acting at computed times}} \\
\quad Reminder & Hit & 232 & 0.0 & 1.3 & 17.2 & \textbf{100.0} \\
\quad Arithmetic sched. & Ex & 230 & 0.0 & 0.0 & 69.6 & \textbf{100.0} \\
\quad Geometric sched. & Ex & 216 & 0.0 & 0.0 & 21.8 & \textbf{94.9} \\
\quad Listed sched. & Ex & 232 & 0.0 & 0.0 & 1.7 & \textbf{97.4} \\
\quad Two deadlines & Ex & 232 & 0.0 & 0.0 & 18.5 & \textbf{100.0} \\
\quad \textcolor{inkgray}{\textit{tier mean}} & & & \textcolor{inkgray}{\textit{0.0}} & \textcolor{inkgray}{\textit{0.3}} & \textcolor{inkgray}{\textit{25.8}} & \textcolor{inkgray}{\textit{98.5}} \\
\addlinespace[2pt]
\multicolumn{7}{@{}l}{\textsc{Revising}} \\
\quad Revision & Ex & 232 & 0.4 & 0.9 & 60.8 & \textbf{99.6} \\
\bottomrule
\end{tabular}}

\caption{\textbf{\bench main results} (exact timing; mean of 1 and 2\,fps; $n$ = items across both rates). Acc: accuracy; MR: macro recall; Hit: reminder hit; Ex: strict execution. RFT: \rft; TFT: \ft; TCom: \method. Tier means are descriptive and computed from unrounded task scores; per-fps and EN/ZH splits are in \cref{tab:supp-perfps,tab:supp-enzh}.}
\label{tab:main}
\end{table}

\paragraph{Open streaming models fail at scheduled actions.}
We evaluate five open streaming VLMs on a stratified 100-item scheduled-action subset drawn directly from \bench (20 items per task across Countdown, Arithmetic, Geometric, Listed, and Two deadlines; balanced 10 EN / 10 ZH and 10 at 1\,fps / 10 at 2\,fps).
Each model runs through its native streaming interface, native clock tags (\eg, ``$<$27s-27s$>$'' or ``$<$27.0 seconds$>$''), and native decoding policy (greedy for OneStreamer, VideoChat3, AURA, and MOSS-VL-Realtime; native sampling $T{=}0.8$, top-$p{=}0.9$, top-$k{=}40$ for JoyAI), evaluated under identical scoring (\cref{tab:external}).
Across all five open systems, none exceeds 10\% overall (JoyAI reaches 40\% on Countdown and 10\% on Two deadlines; the other four score 0\%).
On the full 2,990-item benchmark, \base answers roughly half of telling-time questions (46.9\% tier mean), rarely times visual events (18.7\%), and scores 0.0--0.4\% across all three future-action tiers (\cref{tab:main}).
Fine-tuning on the general streaming replay set alone (\rft) barely changes any tier (0.0--0.9\% on actions), confirming that the gains below stem from timed supervision rather than extra gradient steps.

\begin{table}[t]
\centering\scriptsize
{\setlength{\tabcolsep}{4.5pt}%
\begin{tabular}{@{}lrrrrrr@{}}
\toprule
& \multicolumn{1}{c}{\textbf{Tier 3}} & \multicolumn{4}{c}{\textbf{Tier 4 (Computed)}} & \\
\cmidrule(lr){2-2}\cmidrule(lr){3-6}
\textbf{Model} & \textbf{Count.} & \textbf{Arith.} & \textbf{Geom.} & \textbf{List} & \textbf{2-DL} & \textbf{All $\uparrow$} \\
\midrule
\multicolumn{7}{@{}l}{\textcolor{inkgray}{\textit{Open streaming models (native interfaces, \%)}}} \\
OneStreamer~\cite{zeng2026onestreamer} & 0 & 0 & 0 & 0 & 0 & 0 \\
VideoChat3~\cite{li2026videochat3} & 0 & 0 & 0 & 0 & 0 & 0 \\
AURA~\cite{lu2026aura} & 0 & 0 & 0 & 0 & 0 & 0 \\
JoyAI~\cite{yao2026joyai}$^\dagger$ & 40 & 0 & 0 & 0 & 10 & 10 \\
MOSS-VL-Realtime~\cite{wang2026mossvl} & 0 & 0 & 0 & 0 & 0 & 0 \\
\midrule
\multicolumn{7}{@{}l}{\textcolor{inkgray}{\textit{Fine-tuned from MOSS-VL-Realtime 8B (\%)}}} \\
\rft & 0 & 0 & 0 & 0 & 0 & 0 \\
\ft & \textbf{100} & 80 & 30 & 0 & 20 & 46 \\
\rowcolor{TCrow}
\multicolumn{1}{@{}>{\columncolor{TCrow}[0pt][\tabcolsep]}l}{\textbf{\method}} & \textbf{100} & \textbf{100} & \textbf{100} & \textbf{100} & \textbf{100} & \multicolumn{1}{>{\columncolor{TCrow}[\tabcolsep][0pt]}r@{}}{\textbf{100}} \\
\bottomrule
\end{tabular}}

\caption{\textbf{Open streaming models on 100 stratified scheduled-action items} (strict execution, \%; 20/task, balanced EN/ZH and 1/2\,fps). Tier-3 Countdown (Count.) is separated from four Tier-4 tasks: Arithmetic, Geometric, Listed, and Two deadlines. $^\dagger$JoyAI uses native sampling ($T{=}0.8$, top-$p{=}0.9$, top-$k{=}40$); all others use greedy decoding.}
\label{tab:external}
\end{table}

\paragraph{Timed fine-tuning teaches clock reading and beats, not computed schedules.}
Adding 140,096 timed training examples without unsolicited commitments (\ft) nearly saturates telling time (99.9\% mean: 99.6\% since start, 100.0\% since last query, 100.0\% elapsed bin), lifts visual event timing to 76.4\%, and solves both periodic-beat tasks (97.0\% Periodic count, 99.6\% Countdown; \cref{tab:main}).
Yet at this 131-step cross-attention training budget, \ft averages only \textbf{25.8\%} on acting at computed times (1.7\% Listed schedule, 17.2\% Reminder, 18.5\% Two deadlines, 21.8\% Geometric schedule) and 60.8\% on revisions.
Moreover, \ft collapses whenever the frame rate doubles from 1 to 2\,fps (supplement \cref{tab:supp-perfps}): Reminder drops from 30.2\% to 4.3\%, Geometric schedule from 38.0\% to 5.6\%, Two deadlines from 27.6\% to 9.5\%, and Revision from 82.8\% to 38.8\%.
At 4 and 8\,fps outside timed training (\cref{fig:robust}b--c), \ft's first-action latency scales inversely with frame rate ($\approx 1/\text{fps}$), revealing that without an explicit target in context, the model falls back to counting frames rather than consulting the stream clock.

\section{\method: Temporal Commitments}
\label{sec:method}

\paragraph{Problem formulation.}
A streaming VLM ingests video frames $x_1, x_2, \dots$ paired with text timestamps $t_1 < t_2 < \cdots$ and, at each decision slot $i$, outputs either a silence token or an utterance $y_i$ conditioned on the multimodal history.
A timed request $r$ arriving at time $u$ defines one or more target times $\tau_1, \dots, \tau_k$ (\eg, $\tau_1 = u + 84$ for ``remind me in 84 seconds,'' or an increasing sequence for a schedule).
The model must speak at the slots where $t_i = \tau_j$ and stay silent elsewhere.

\begin{figure}[t]
\centering
\includegraphics[width=\columnwidth]{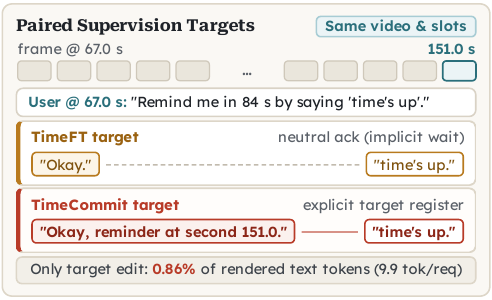}
\vspace{-0.35em}
\caption{\textbf{\method supervision.} Both \ft and \method see identical frames, requests, and action-slot labels (silences omitted); only the acknowledgment differs by stating the explicit target timestamp.}
\label{fig:method}
\end{figure}

\paragraph{Temporal commitments.}
\method changes only what the assistant says when a target is created or updated (\cref{fig:method}, \cref{tab:paired-examples}).
Instead of a neutral acknowledgment (``Okay.''), the model states the computed target(s) in natural language (``Okay, I'll let you know at second $\tau_1$.''), restates the next target on multi-action turns, writes ``Event observed. Next reminder at second $e{+}D$.'' at visual anchors, and states revised targets on user updates (``Okay, moved to second 40.3.'').
Because the commitment remains in stream history as ordinary text, keeping time reduces from maintaining an implicit latent timer across hundreds of frames to comparing each frame's timestamp against an explicit target in context.

\begin{table*}[t]
\centering\scriptsize
\renewcommand{\arraystretch}{1.12}
\setlength{\tabcolsep}{4pt}
\begin{tabularx}{\textwidth}{@{}l p{0.21\textwidth} X@{}}
\toprule
\textbf{Task family} & \textbf{\ft target (stripped)} & \textbf{\method target (explicit commitment retained)} \\
\midrule
Reminder (EN) & ``Okay.'' $\to$ ``ping.'' & ``Okay, reminder at second 104.1.'' $\to$ ``ping.'' \\
Arithmetic (EN) & ``Okay.'' $\to$ ``1'', ``2'', \ldots & ``Okay, the numbers go at seconds 86.7, 90.7, 96.7, 104.7, 114.7, 126.7, and 140.7.'' $\to$ ``1'', ``2'', \ldots \\
Geometric (EN) & ``1.'' $\to$ ``2'', ``3'', \ldots & ``1. The next numbers at seconds 27.4, 39.4, 63.4, and 111.4.'' $\to$ ``2'', ``3'', \ldots \\
Listed (EN) & ``Okay.'' $\to$ ``1'', ``2'', \ldots & ``Sure, I'll count at seconds 160.0, 164.0, 171.0, and 191.0.'' $\to$ ``1'', ``2'', \ldots \\
Two deadlines (EN) & ``go.'' $\to$ ``time is up.'' & ``go. Next reminder at second 108.0.'' $\to$ ``time is up.'' \\
Revision (EN) & ``Okay.'' $\to$ ``Okay.'' $\to$ ``reminder.'' & ``Okay, I'll remind you at second 23.1.'' $\to$ ``Okay, moved to second 40.3.'' $\to$ ``reminder.'' \\
Event-anchored (EN) & ``Event observed.'' $\to$ ``reminder.'' & ``Event observed. Next reminder at second 115.5.'' $\to$ ``reminder.'' \\
Bilingual (ZH) & ``Okay.'' (``Hao de.'') $\to$ action & Mirrors EN in Chinese (\eg, reminder ``at second 81.0''; listed ``at seconds 48.0, 53.0, 66.0, 82.0, 93.0''; App.~\ref{supp:protocol}). \\
\bottomrule
\end{tabularx}
\caption{\textbf{Paired supervision targets (\ft vs.\ \method).} Examples from timed training (and \cref{fig:realvideo} for event-anchored timing; Chinese row glossed in English; silences omitted). Removing unsolicited commitment spans edits only 0.86\% of rendered training text tokens (9.9 tokens/request) while keeping videos, requests, and action-slot labels identical.}
\label{tab:paired-examples}
\end{table*}

\paragraph{Controlled training setup.}
All fine-tuned variants start from public 8B MOSS-VL-Realtime~\cite{wang2026mossvl} with full-parameter tuning (vision, projector, and LLM), AdamW (wd 0.1, seed 42), 8,192 max tokens, 1--768 frames, and focal decision loss ($\gamma{=}2.0$, micro-batch $\alpha$ scaling; full spec in \cref{supp:protocol}).
The timed corpus has 140,096 bilingual rows at 0.5/1/2\,fps (24,275/59,466/56,355) covering all five tiers plus 39,150 auxiliary timed examples, mixed with 127,576 general streaming/offline replay rows (126,400 video, 1,010 image, 166 text).
\method and \ft share identical rows and differ solely in span-level removal of unsolicited future-target commitments for \ft (retaining user-requested time answers in 14.1\% of rows), editing 0.86\% of rendered text tokens (9.9 tokens/request).
All three variants train for 131 steps at global batch size 2,048 (13-step warm-up to $10^{-5}$, cosine decay to $10^{-6}$): \ft and \method complete 1.00 epoch over 267,672 rows, whereas \rft (replay only, matched steps) runs 2.10 epochs; \ft ran fresh on 128 GPUs while \method and \rft ran on 64 GPUs with identical global batch size and schedule.

\section{Experiments}
\label{sec:experiments}

\paragraph{Evaluation protocol.}
All evaluations of \base, \rft, \ft, and \method (and OneStreamer, VideoChat3, and AURA in \cref{tab:external}) use greedy decoding under the streaming protocol of \cref{sec:benchmark}; JoyAI uses its native sampling policy ($T{=}0.8$, top-$p{=}0.9$, top-$k{=}40$).
Model differences are paired by item; 95\% confidence intervals use 10,000 parent-video bootstrap resamples and capture item/video sampling variability rather than multi-seed training variance, as each fine-tuned variant is trained once.

\paragraph{Main \bench results.}
\method matches \ft on telling time (99.6\% vs.\ 99.9\%) and acting on beats (99.8\% vs.\ 98.3\%) while closing virtually the entire gap on computed future times (\textbf{98.5\%} vs.\ 25.8\%) and revisions (\textbf{99.6\%} vs.\ 60.8\%; \cref{tab:main}).
Gains are largest where \ft collapses: Listed schedule ($1.7\% \to 97.4\%$), Reminder ($17.2\% \to 100.0\%$), Two deadlines ($18.5\% \to 100.0\%$), and Geometric schedule ($21.8\% \to 94.9\%$).
On the 100-item external-model panel (\cref{tab:external}), \method solves \textbf{100/100} items versus 46/100 for \ft and 0--10/100 for open streaming models.
Performance is balanced across English and Chinese (\cref{supp:results}, \cref{tab:supp-enzh}), and remains consistent between 1 and 2\,fps (94.4--100.0\% across every action task, whereas \ft plunges at 2\,fps).
One clear regression appears on \emph{Since event end} (55.2\% vs.\ 68.5\% exact; $-18.1$ points at 1\,fps, $-8.6$ at 2\,fps): both models subtract accurately from the last-visible time they state, so the exact gap stems from one-frame boundary offsets (71/104 errors for \method vs.\ 57/73 for \ft; tolerant accuracy reaches 94.0\% vs.\ 96.6\%).

\begin{figure*}[t]
\centering
\includegraphics[width=\textwidth]{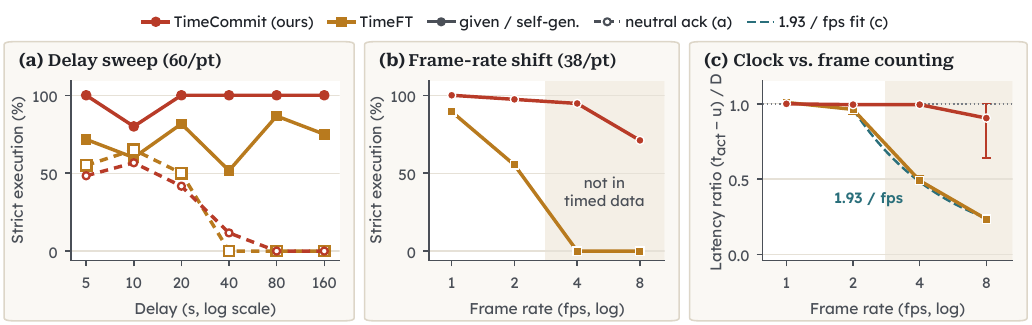}
\vspace{-0.15em}
\caption{\textbf{Robustness and clock vs.\ frame counting.}
(a)~Delay sweep on reminders with given commitment (filled) or neutral ack (hollow); 60/pt, log scale.
(b)~Frame-rate shift (self-generated; timed training covers 0.5--2\,fps; 38/rate, $D{\in}[10,17]$\,s).
(c)~Normalized latency $y{=}(t_{\text{act}}{-}u)/D$ (mean and 10th--90th percentiles, 38 groups): \ft scales as $1.93/\text{fps}$ across 2--8\,fps ($0.96{\to}0.49{\to}0.23$), while \method stays near $1.0$.}
\label{fig:robust}
\end{figure*}

\paragraph{Delay sweep, frame-rate shift, and error diagnosis.}
\Cref{fig:robust}a sweeps reminder delays from 5 to 160\,s (\cref{tab:supp-robust}).
Under neutral acks, both models drop to 0.0\% at 80 and 160\,s; under given commitments, \method hits 100.0\% at 5, 20, 40, 80, and 160\,s, with one dip to 80.0\% (48/60) at 10\,s where all 12/12 failures occur exclusively at 2\,fps (9 EN, 3 ZH; 0/30 at 1\,fps), firing 2.0--2.5\,s early (11.5--12.0\,s vs.\ 14.0\,s).

\Cref{fig:robust}b evaluates 38 reminder groups ($D\in[10,17]$\,s) at 1, 2, 4, and 8\,fps.
\ft drops from 89.5\% (1\,fps) and 55.3\% (2\,fps) to 0.0\% at 4 and 8\,fps, while \method achieves 100.0\%, 97.4\%, 94.7\%, and 71.1\% (4 \& 8\,fps paired gain: $+82.9$ points, 95\% CI [69.7, 93.4], $n{=}76$).
\Cref{fig:robust}c confirms frame counting via normalized latency $y=(t_{\text{act}}-u)/D$: beyond 1\,fps, \ft halves from 2 to 4\,fps ($0.963\to 0.490$) and quarters at 8\,fps ($0.234$), fitting $1.93/\text{fps}$ across $\{2,4,8\}$\,fps ($\Delta=\text{MSE}(a/\text{fps})-\text{MSE}(b)=-0.091$; fitted on per-group unrounded latency ratios across all four rates $\{1,2,4,8\}$, $a{=}1.24\pm 0.05$, $\Delta=-0.053$, [$-0.056$, $-0.050$]).
\method stays at 1.000, 0.995, 0.995, and 0.905 (median 1.000 at all rates; $\Delta=+0.300$, [0.270, 0.325]).
All 11/38 \method failures at 8\,fps are early triggers: 1 omits its commitment ($-9.0$\,s), 2 fire 0.1--0.4\,s early (1--3 slots), and 8 fire 2.0--8.2\,s early despite writing the exact target, revealing residual frame-density pull at $4\times$ max timed-training fps.

\begin{table}[t]
\centering\scriptsize
{\setlength{\tabcolsep}{4.5pt}%
\begin{tabular}{@{}lrrrrr@{}}
\toprule
 & \multicolumn{2}{c}{\textbf{SB-PO} ($\uparrow$)} & \textbf{OmniMMI} & \textbf{OVO} & \textbf{FastBench} \\
\cmidrule(lr){2-3}
\textbf{Model} & time & ans & PA ($\uparrow$) & (3 sc., $\uparrow$) & (all, $\uparrow$) \\
\midrule
\base & 54.4 & 54.4 & \textbf{65.0} & 69.9 & \textbf{44.2} \\
\rft & 54.8 & 54.8 & 64.5 & 68.2 & 43.0 \\
\ft & \textbf{64.0} & \textbf{62.8} & 44.5 & 69.5 & 39.6 \\
\rowcolor{TCrow}
\multicolumn{1}{@{}>{\columncolor{TCrow}[0pt][\tabcolsep]}l}{\textbf{\method}} & 62.4 & 61.2 & 53.0 & \textbf{70.9} & \multicolumn{1}{>{\columncolor{TCrow}[\tabcolsep][0pt]}r@{}}{42.9} \\
\bottomrule
\end{tabular}}

\caption{\textbf{General streaming benchmarks}: StreamingBench~\cite{lin2024streamingbench} proactive output (SB-PO, $n{=}250$, timing/answer), OmniMMI~\cite{wang2025omnimmi} proactive alerting (PA, $n{=}200$), OVO-Bench~\cite{li2025ovobench} (equal mean over Backward, Real-Time, Forward; $n{=}1{,}640$), and FastBench~\cite{hu2026fastbench} (306 QA pairs across 300 videos, Qwen3-235B-A22B-Instruct-2507~\cite{yang2025qwen3} judge).}
\label{tab:general}
\end{table}

\paragraph{General streaming benchmarks.}
\Cref{tab:general} shows side effects across four general suites.
Timed fine-tuning improves StreamingBench PO timing over \base ($+9.6$ for \ft at 64.0\%, $+8.0$ for \method at 62.4\%; answer trails timing by 1.2 points vs.\ 0.0 for \base/\rft), and \method leads OVO-Bench ($n{=}1{,}640$; 70.9\% vs.\ 69.9\% \base; \rft's 68.2\% and FastBench 43.0\% may reflect its 2.10$\times$ replay exposure).
However, both timed models drop on OmniMMI PA vs.\ \base (65.0\% $\to$ 53.0\% for \method, $-12.0$ points; 44.5\% for \ft, $-20.5$ points), and FastBench dips slightly (44.2\% $\to$ 42.9\% vs.\ 39.6\% for \ft).
\method reduces forgetting relative to \ft ($+8.5$ OmniMMI PA, $+3.3$ FastBench), though broader replay remains important for deployment.

\begin{figure*}[t]
\centering
\includegraphics[width=\textwidth]{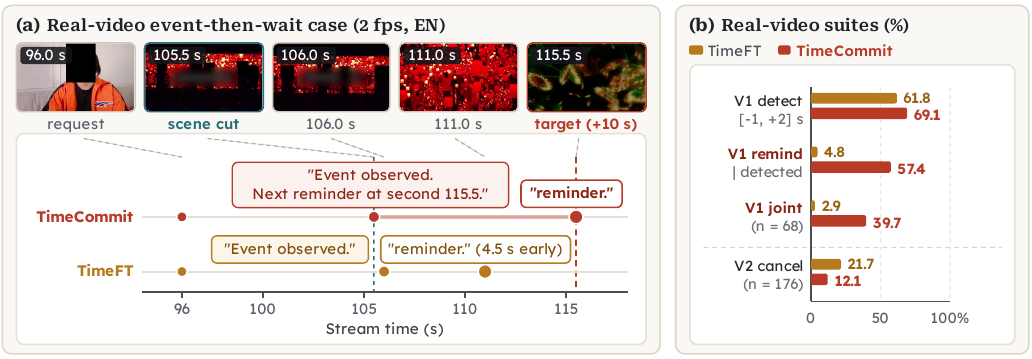}
\vspace{-0.15em}
\caption{\textbf{Real-video event-anchored timer (2\,fps, EN) and suite summary.} (a)~Request at 96\,s: say ``Event observed'' when people walk through man-made environments, then ``reminder'' 10\,s later. \method writes the target at the cut and reminds at 115.5\,s; \ft fires 4.5\,s early. Dotted connectors map thumbnails to stream timestamps. (b)~Summary across real-video event-then-wait (V1, $n{=}68$; \cref{tab:supp-rv}) and event-cancel (V2, $n{=}176$). Source: OmniMMI (QVHighlights); faces and venue signage redacted.}
\label{fig:realvideo}
\end{figure*}

\paragraph{Real-video event-anchored timers and cancellations.}
On the 68-view \emph{event-then-wait} set (17 cuts $\times$ 2 languages $\times$ 2 rates; \cref{fig:realvideo}, \cref{tab:supp-rv}), \method reaches \textbf{39.7\%} (27/68) vs.\ \textbf{2.9\%} (2/68) for \ft ($+36.8$ points, 95\% CI [22.1, 52.9]) across all delays (10/30/60\,s), languages, and rates.
Decomposing detection vs.\ conditional timing explains the gain: both detect the cut in $[-1,+2]$\,s comparably (\textbf{69.1\%} [47/68] vs.\ \textbf{61.8\%} [42/68]), yet \emph{given} detection, \method hits the $\pm 1$\,s reminder on \textbf{57.4\%} (27/47) vs.\ \textbf{4.8\%} (2/42) for \ft, a 12$\times$ gain in post-event timekeeping.

On the 176-view \emph{event-cancel} set (60 appear + 116 non-appear, equal stratum weight), \method scores \textbf{12.1\%} vs.\ \textbf{21.7\%} for \ft ($-9.6$ points, [$-18.8$, $-0.2$]; 14/60 vs.\ 26/60 appear, 1/116 vs.\ 0/116 non-appear).
On appear views, \method fires fewer canceled reminders (10/60 vs.\ 19/60) but misses detection on 40/60 views vs.\ 21/60, mostly reporting the cut $>2$\,s late (\textbf{38/60} vs.\ 10/60, with 4 \method views failing both detection and cancellation), mirroring its \emph{Since event end} boundary lag.
On non-appear views, both models emit false-alarm scene reports on 115/116 views (99.1\%), while \method hits the exact deadline on 11/116 vs.\ 5/116 for \ft.
Inserting a written cancellation (``Plan canceled. No reminder.'') at the event frame suppresses reminders on 60/60 views (100\%) for \emph{both} models, confirming the bottleneck is missing visual-cancellation training data rather than inability to follow written cancellations.

\section{Why Commitments Work}
\label{sec:mechanism}

To determine whether \method succeeds because the written commitment is actively read at inference time, rather than purely from an implicit representation change during training, we intervene directly on the acknowledgment slot while holding the video and user request fixed.

\begin{figure*}[t]
\centering
\includegraphics[width=\textwidth]{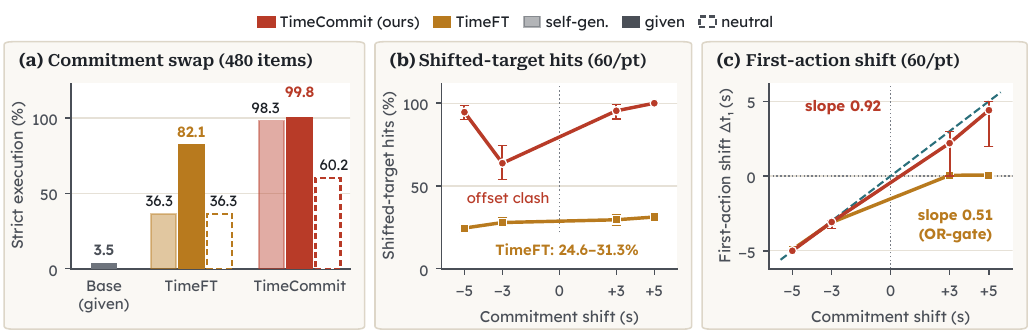}
\vspace{-0.45em}
\caption{\textbf{Commitments work as readable, symmetrically editable state.}
(a)~Commitment swap (480 items): \base given a commitment scores 3.5\%; supplying one lifts \ft ($36.3\%{\to}82.1\%$) while neutralizing the initial ack drops \method ($98.3\%{\to}60.2\%$).
(b)~Shifted-target hit rate (\%) under $\pm 3, \pm 5$\,s shifts (60/dose, 95\% CI).
(c)~Mean first-action shift $\Delta t_1{=}t_{\text{first}}{-}t_{\text{orig}}$ (with 10th--90th percentiles): \method follows $y{=}x$ symmetrically (slope 0.92; median equals shift at all doses), whereas \ft acts as an earliest-trigger OR-gate ($\min(\text{shift},0)$, slope 0.51).}
\label{fig:mechanism}
\end{figure*}

\paragraph{Commitment swap.}
On 480 items across six computed-time and revision tasks (\cref{fig:mechanism}a, \cref{tab:supp-swap}), we populate the initial acknowledgment with the model's own reply (\emph{self-generated}), a correct commitment (\emph{given}), or a neutral reply (\emph{neutral}).
Supplying a commitment lifts \ft by $+45.8$ points ($36.3\%\to 82.1\%$; Listed $3.8\%\to 83.8\%$, Reminder $22.5\%\to 88.8\%$), whereas neutralizing \method's initial ack drops it by $-38.1$ points ($98.3\%\to 60.2\%$; pooled $2\times 2$ text effect $+42.7$ points, [39.4, 46.0]).
Because only the \emph{initial} ack is swapped, neutralizing it sharply drops single-turn Reminder ($100.0\%\to 32.5\%$), Listed (28.8\%), and Two deadlines (41.3\%), while multi-action schedules and Revision still let \method write later commitments (accounting for most of its residual 60.2\%, alongside a $+10.0$-point weight residual on neutral Reminder).
\base given the same commitment scores just 3.5\% (1.0\% neutral), showing reading commitments still requires timed tuning; \method also beats \ft under matched given text (99.8\% vs.\ 82.1\%), and \ft self equals neutral on all 480/480 items.

\paragraph{Symmetric editing vs.\ asymmetric OR-gating.}
Shifting the written schedule by $\pm 3$ or $\pm 5$\,s ($n{=}60$ Listed items/dose, offsets $[8,20,38,62]$\,s after $u{=}4$\,s; \cref{fig:mechanism}b--c, \cref{tab:supp-shift}) moves \method's first action symmetrically at slope \textbf{0.92\,s/s} ([0.89, 0.95]; median $\Delta t_1$ equals the exact shift at all four doses, while rare extra early utterances on imperfect runs pull mean $\Delta t_1$ slightly below $+3/+5$\,s), hitting 94.6--100.0\% of shifted targets at $-5,+3,+5$\,s and completing 41.7--85.0\% of full shifted schedules.
\ft completes \textbf{0.0\%} at every dose with slope \textbf{0.51} ([0.50, 0.51]): trajectories reveal an \textbf{asymmetric earliest-trigger OR-gate} between prompt and commitment.
On negative shifts, the written time arrives first and \ft fires early ($\Delta t_1{=}-5$\,s on 55/60 at $-5$\,s, $-3$\,s on 54/60 at $-3$\,s, slope $\approx 1$); on positive shifts, the original schedule arrives first and \ft ignores the delayed text ($\Delta t_1{=}0$\,s on 57/60 at $+3$\,s, 56/60 at $+5$\,s, slope $\approx 0$), averaging $\approx 0.50$.
Only \method holds silence past the original time to honor delayed commitments.

\paragraph{Diagnosis of the $-3$\,s dip.}
\method's isolated $-3$\,s dip (63.8\% hits, 41.7\% complete; \cref{fig:mechanism}b) stems from a lexical-numeral clash: 25/30 ZH views succeed vs.\ 0/30 EN (and 0/60 revert to unshifted targets).
Shifting gold targets $[12,24,42,66]$ by $-3$\,s gives $[9,21,39,63]$, placing 21 and 39 just 1\,s \emph{after} raw prompt offsets ``20'' and ``38''; all 15/15 EN 1\,fps views fire at $[9.0, 20.0, 38.0, 63.0]$, whereas at $-5$\,s ($[7,19,37,61]$) targets precede those numerals and accuracy rebounds (94.6\% hits / 85.0\% complete).
On legitimate user revisions ($n{=}60$), \method completes 96.7\% vs.\ 48.3\% for \ft ($+48.3$ points, [36.7, 58.3]).

\section{Discussion, Limitations, and Impact}
\label{sec:discussion}

\paragraph{Limitations.}
First, \bench prints stream timestamps as text to isolate time \emph{use} from pixel clock reading.
Second, 11 of 13 main tasks run on unmodified passive video (3 telling-time questions and 8 synthetic schedules) while 2 overlay colored squares, and the real-video set is small (17 hard-cut events with model-assisted confirmation rather than independent human localization); scaling to hundreds of human-verified semantic events and adding blind-video controls are key next steps.
Third, fine-tuned variants share one 8B cross-attention backbone (MOSS-VL-Realtime) and one seed at a fixed large-batch update budget (131 steps), so bootstrap CIs capture item/video sampling rather than training variance; it remains open how implicit timing behaves under much larger optimizer-step budgets or dense-attention backbones, and how commitments separate optimization efficiency from runtime causal steerability.
Fourth, full-parameter timed tuning introduces visual-timing trade-offs on \emph{Since event end} ($-13.3$), \emph{event-cancel} ($-9.6$, 99.1\% non-appear false alarms), and OmniMMI PA ($-12.0$ vs.\ \base), motivating visually triggered cancellation data and broader replay.

\newpage
\paragraph{Broader impact, safety, and data governance.}
Time-sensitive assistants (\eg, cooking, medication, driving) pose safety risks from misses, premature triggers, or uncalibrated cancellations: \method still misses 60.3\% of real-video event-then-wait views and false-alarms on 99.1\% of non-appear cancel views, so current models must not be used in safety-critical settings without external deterministic alarms.
For responsible release, \bench ships benchmark annotations, upstream video IDs, deterministic overlay scripts, and evaluation/scoring code only, with zero raw third-party videos or frames (respecting Ego4D~\cite{grauman2022ego4d} and YouTube terms) and no training datasets, isolating QVHighlights-derived annotations under CC-BY-NC-SA-4.0 (\cref{supp:provenance}).

\section{Conclusion}
\label{sec:conclusion}

Streaming video-language models can learn to tell time accurately and still fail to keep it.
\bench makes this gap measurable across five tiers, delay and frame-rate shifts, and real-video event-anchored timers.
\method closes most of the deficit on computed future times, out-of-range frame rates, revisions, and conditional real-video timekeeping by editing only 0.86\% of training text tokens to state explicit target timestamps in context.
Interventions confirm that these commitments act as readable, symmetrically editable state, while failure diagnostics pinpoint remaining errors in visual event timing and cancellation.

\clearpage
\nobalance

{\small
\bibliographystyle{ieeenat_fullname}
\bibliography{main}
}

\clearpage
\appendix
\renewcommand{\thesection}{\Alph{section}}
\renewcommand{\thetable}{S\arabic{table}}
\renewcommand{\thefigure}{S\arabic{figure}}
\setcounter{table}{0}
\setcounter{figure}{0}
\section{Streaming Protocol, Training, and Scoring Details}
\label{supp:protocol}

\paragraph{Input format and timestamp grid.}
Video frames are decoded causally via PyAV at a fixed nominal frame rate (1 or 2\,fps in the main set; 1, 2, 4, or 8\,fps in the frame-rate shift set; 0.5, 1, or 2\,fps in timed training).
Each frame is preceded by its timestamp in text (\eg, ``65 seconds''), and every user turn is prefixed with its arrival time at 0.1\,s decimal precision (\eg, ``[65.0 seconds]'').
At every frame slot, the model outputs either the silence token (\texttt{<|silence|>}) or text.
Decoding is greedy for all evaluations of \base, \rft, \ft, and \method, as well as OneStreamer~\cite{zeng2026onestreamer}, VideoChat3~\cite{li2026videochat3}, and AURA~\cite{lu2026aura}; JoyAI~\cite{yao2026joyai} runs under its native sampling policy ($T{=}0.8$, top-$p{=}0.9$, top-$k{=}40$).

\paragraph{Full training specification.}
All fine-tuned models start from the public 8B MOSS-VL-Realtime checkpoint~\cite{wang2026mossvl} with full-parameter fine-tuning (vision encoder, projector, and language model trainable), AdamW ($\beta_1{=}0.9$, $\beta_2{=}0.95$, weight decay 0.1, seed 42), maximum sequence length 8,192 tokens, 1--768 video frames, global batch size 2,048 (micro-batch size 1), 131 optimizer steps (13-step linear warm-up to peak LR $10^{-5}$, cosine decay to $10^{-6}$), and the backbone's per-token focal decision loss ($\gamma{=}2.0$ over silence/response tokens, micro-batch $\alpha$ scaling).
The timed corpus contains 140,096 bilingual examples (24,275 at 0.5\,fps; 59,466 at 1\,fps; 56,355 at 2\,fps): 14,095 telling time, 14,179 timing events, 10,300 acting on beats, 59,132 acting at computed times (including 8,000 long-wait reminders), 3,240 revisions, and 39,150 auxiliary timed examples (event onset/duration questions, visual duration comparison, frame-rate reading, text-based reminder cancellation, and silent negatives for non-occurring events).
The fixed replay set comprises 127,576 examples from a multi-source streaming/offline instruction mixture covering streaming descriptions and commentary (33,593), streaming VQA (32,731), event notifications (22,074), offline VQA and instruction following (15,189), repetition and event counting (14,856), general QA over background video (5,855), and step recognition (3,278); 126,400 contain video, 1,010 images, and 166 text only.
At 131 steps $\times$ 2,048 = 268,288 seen examples, \ft and \method complete 1.00 epoch over the 267,672 combined examples, whereas \rft (replay only, matched optimizer steps) completes 2.10 epochs over the 127,576 replay set.
All fine-tuned variants share this fixed replay subset; \ft ran fresh on 128 GPUs while \method and \rft ran on 64 GPUs with identical global batch size, data schedule, and hyperparameters.

\paragraph{Commitment removal for \ft.}
\ft uses the exact same examples as \method, removing unsolicited future-target commitment spans at the span level while retaining user-requested time answers (kept in 14.1\% of timed rows).
This edit modifies 0.86\% of rendered training text tokens (visual tokens excluded; 9.9 tokens per timed request).
Chinese commitment templates mirror the English templates in \cref{tab:paired-examples} (\eg, Reminder neutral ``Hao de.'' vs.\ commitment stating ``at second 81.0''; Listed/Arithmetic/Geometric schedules stating the full target second list; Two deadlines and Revision stating both or updated target seconds).

\paragraph{Exact scoring and preprocessing rules.}
For telling-time and event-timing questions, gold values are defined at the asking timestamp and scoring evaluates the extracted post-query answer (last number in the first post-query reply for numeric accuracy; last option letter in the final turn for bin macro recall) without requiring the reply to land on the asking slot.
For \emph{Since event end}, benchmark files store the first-invisible-frame anchor on disk and the official scorer applies the last-visible-frame offset ($+1/\text{fps}$: $+1.0$\,s at 1\,fps, $+0.5$\,s at 2\,fps) consistently across all models.
For scheduled actions, exact timing requires utterances on the exact target decision slot(s).
Periodic count anchors label~1 one full period after stream start and increments by~1 every period until stream end; exact timing requires every beat on slot with exact label and zero extra speech, whereas tolerant timing uses phase-free beat F1 (best-phase offset $\phi$ maximizing F1) within $\max(0.5/\text{fps}, 0.2\times\text{period})$.
Under tolerant timing, numeric answers allow deviation $\max(2\,\text{s}, 0.2|g|)$ from gold $g$, schedule/deadline actions allow $\pm 1$\,s, and bin tasks have no tolerance.
For every model, instruction-slot acknowledgments (including next-frame continuations) are removed before action scoring, and utterances are truncated to their first clause via deterministic punctuation splitting (splitting on sentence delimiters, and when a commitment cue appears in that first sentence, on the first comma or spaced dash) so written commitments are never misparsed as actions.

\paragraph{Evaluation models and event verification.}
All synthetic \bench ground truths and evaluations are programmatic and deterministic with no LLM in the loop.
For the real-video suite, early visual-event pilots used \texttt{Qwen3.8-27B} and subsequent confirmation used two context-isolated \texttt{gpt-6.1-sol} frame readers verifying that each event description first appeared within 1\,s of the deterministic hard scene cut; on non-cut semantic boundaries, only 1 of 20 pilot items passed strict human annotator calibration, motivating restriction of primary scoring to deterministic hard cuts.
For general streaming benchmarks, FastBench follows its official evaluation protocol using \texttt{Qwen3-235B-A22B-Instruct-2507}~\cite{yang2025qwen3} as judge across all 306 QA pairs (300 videos).

\section{Dataset Provenance, Licensing, and Governance}
\label{supp:provenance}

\begin{table*}[t]
\centering\scriptsize
\renewcommand{\arraystretch}{1.02}
\setlength{\tabcolsep}{3.4pt}
\begin{tabularx}{\textwidth}{@{} >{\raggedright\arraybackslash}p{0.15\textwidth} r >{\raggedright\arraybackslash}p{0.27\textwidth} >{\raggedright\arraybackslash}p{0.20\textwidth} >{\raggedright\arraybackslash}X @{}}
\toprule
\textbf{Suite / Split} & \textbf{Items (Clips)} & \textbf{Underlying Video Sources} & \textbf{Upstream Terms / License} & \textbf{Public Release Mechanism} \\
\midrule
Main set (13 tasks) & 2,990 (116) & ProactiveVideoQA~\cite{wang2025proactivevideoqa} (36: 31 Ego4D, 5 TV), RIVER~\cite{shi2026river} (32: 5 Ego4D, 27 YT), OVO-Bench~\cite{li2025ovobench} (30), OmniMMI~\cite{wang2025omnimmi} (7: 5 Ego4D, 2 YT), ViSpeak~\cite{fu2025vispeak} (7: 6 CCTV, 1 film), ESTP~\cite{grauman2022ego4d} (4 Ego4D) & Ego4D signed NDA; YouTube ToS; third-party TV/film/CCTV copyrights (0/116 redistributable) & Annotations + upstream clip IDs + 232 deterministic overlay recipes + renderer only; \textbf{zero raw videos}; optional clean CC-BY background swap mode. \\
\addlinespace[2pt]
FPS shift \& Mech.\ (delay, swap, shift/rev.) & 1,472 (155) & FineGym~\cite{shao2020finegym} (155 YouTube IDs; passive backgrounds, no visual overlay) & FineGym annotations + YouTube ToS (no raw video hosting) & Annotations (152 FPS, 480 swap, 360 delay, 480 shift/rev./ctrl.) + 155 FineGym IDs + official fetch guide (runnable on any passive video). \\
\addlinespace[2pt]
Real-video (QVHighlights part) & 152 (38 inst.) & QVHighlights~\cite{lei2021qvhighlights} via OmniMMI~\cite{wang2025omnimmi} / RIVER~\cite{shi2026river} (YouTube IDs) & \textbf{CC-BY-NC-SA-4.0} inherited; no raw video/frame redistribution & Isolated sub-package under CC-BY-NC-SA-4.0 with attribution/changes notice + local frame-extraction script. \\
\addlinespace[2pt]
Real-video (Breakfast part) & 120 (30 inst.) & Breakfast Actions~\cite{kuehne2014breakfast} (23 non-appear + 7 descriptive) & CC-BY-4.0 & Source IDs + official download URL + local frame-extraction script (28 descriptive action-completion views excluded from primary hard-cut scoring). \\
\addlinespace[2pt]
Timed training data & 140,096 & Public YouTube-derived clips + synthetic colored-square overlays & YouTube ToS (0 raw videos redistributable) & Not redistributed; the paper specifies task templates and commitment formats (\cref{tab:paired-examples}, \cref{supp:protocol}) so users may reconstruct timed data on any clean corpus. \\
\addlinespace[2pt]
Replay set & 127,576 & Internal multi-source streaming/offline instruction mixture & Mixed internal/public sources & Not redistributed; users may pair timed data with any open streaming SFT mixture. \\
\bottomrule
\end{tabularx}
\caption{\textbf{Full video provenance, licensing, and zero-redistribution release governance across all \bench suites and training sets.} Zero raw third-party videos or extracted frames are redistributed. The 480-item shift/revision suite comprises 420 base items (60 each of unshifted gold, $-3/+3/+5$\,s shift, one-beat, absurd-target, and legitimate user revision) plus the 60-item $-5$\,s dose. In total, the real-video package holds 272 views: 84 event-then-wait views (68 primary QVHighlights + 16 descriptive Breakfast) and 188 event-cancel views (176 primary [84 QVHighlights + 92 Breakfast] + 12 descriptive Breakfast). The companion benchmark package also includes three optional 200-item FineGym generalization splits (unseen paraphrases, unseen durations, and unseen listed schedules) not evaluated in the main tables.}
\label{tab:supp-provenance}
\end{table*}

\Cref{tab:supp-provenance} lists every underlying video source, upstream license constraint, and public release mechanism.
Four main-set tasks contain slightly fewer than 116 clips per rate because clips too short to fit the sampled geometric/arithmetic schedule or duration-bin span are omitted cleanly during generation (leaving 114/fps on Elapsed bin and Duration bin, 115/fps on Arithmetic schedule, and 108/fps on Geometric schedule; 1,495 items/fps $\times 2 = 2{,}990$).
Across all traceable training records (95,789/140,096 timed training rows, 68.4\%; and 86,938/127,576 replay rows, 68.1\%), zero evaluation clips or spans overlap with training; 44,307 timed rows (31.6\%: 40,211 synthetic-overlay clips and 4,096 duration-compare clips) and 40,638 replay rows (31.9\%) lack recoverable parent IDs and could not be checked by ID match (1 of 105 parent video keys covering the 116 main-set clips is similarly unresolved).
Main-set synthetic prompts in training and evaluation share structured bilingual task families; systematically benchmarking unseen paraphrase templates (beyond the optional FineGym splits included in the companion release), concurrent overlapping timers, and variable frame rates remains important future work.

\section{Additional Quantitative Results}
\label{supp:results}

\paragraph{Per-frame-rate, tolerant, and bilingual breakdowns.}
\Cref{tab:supp-perfps}, \cref{tab:supp-tolerant}, and \cref{tab:supp-enzh} report the complete main-set breakdowns by frame rate, timing tolerance, and language.
On \emph{Duration bin}, both \ft (89.2\% EN vs.\ 78.3\% ZH) and \method (89.8\% vs.\ 74.9\%) score higher in English than Chinese, whereas on all computed-time and revision tasks \method is balanced across both languages (93.5--100.0\% EN; 95.7--100.0\% ZH).

\paragraph{External open-model validation.}
To verify our streaming adaptations for the four external models in \cref{tab:external}, we ran each adapted runner on OmniMMI~\cite{wang2025omnimmi} proactive alerting ($n{=}200$) and compared against Table~13 of~\cite{zeng2026onestreamer}: OneStreamer 48.0 vs.\ 50.0, AURA 37.0 vs.\ 37.5, VideoChat3 17.5 vs.\ 23.0, and JoyAI 9.5 vs.\ 16.0 (noting the 5.5--6.5 point gap on VideoChat3 and JoyAI under native prompting).
Mage-VL~\cite{yang2026magevl} does not release a proactive streaming prompting recipe and is excluded.

\paragraph{Figures and privacy.}
All video frames shown in \cref{fig:realvideo} originate from OmniMMI~\cite{wang2025omnimmi} (QVHighlights~\cite{lei2021qvhighlights}), used purely as illustrative low-resolution thumbnails with faces and identifiable venue signage redacted.

\vspace{0.25em}
\noindent\begin{minipage}{\columnwidth}
\centering\scriptsize
\setlength{\tabcolsep}{4pt}
\begin{tabular}{@{}lrrr>{\columncolor{TCrow}[\tabcolsep][0pt]}r@{}}
\toprule
\textbf{Slice} & \textbf{Events} & \textbf{Views} & \textbf{\ft} & \multicolumn{1}{>{\columncolor{TCrow}[\tabcolsep][0pt]}r@{}}{\textbf{\method $\uparrow$}} \\
\midrule
\multicolumn{5}{@{}l}{\textcolor{inkgray}{\textit{By assigned delay}}} \\
\quad 10\,s & 5 & 20 & 10.0 & \textbf{30.0} \\
\quad 30\,s & 5 & 20 & 0.0 & \textbf{35.0} \\
\quad 60\,s & 7 & 28 & 0.0 & \textbf{50.0} \\
\addlinespace[1pt]
\multicolumn{5}{@{}l}{\textcolor{inkgray}{\textit{By language}}} \\
\quad English & 17 & 34 & 0.0 & \textbf{35.3} \\
\quad Chinese & 17 & 34 & 5.9 & \textbf{44.1} \\
\addlinespace[1pt]
\multicolumn{5}{@{}l}{\textcolor{inkgray}{\textit{By frame rate}}} \\
\quad 1\,fps & 17 & 34 & 2.9 & \textbf{41.2} \\
\quad 2\,fps & 17 & 34 & 2.9 & \textbf{38.2} \\
\addlinespace[1pt]
\multicolumn{5}{@{}l}{\textcolor{inkgray}{\textit{Detection vs.\ conditional timing}}} \\
\quad Event detected ($[-1,+2]$\,s) & 17 & 68 & 61.8 & \textbf{69.1} \\
\quad Reminder $\pm 1$\,s $|$ detected & 17 & 42/47 & 4.8 & \textbf{57.4} \\
\midrule
\rowcolor{TCrow}
\multicolumn{1}{@{}>{\columncolor{TCrow}[0pt][\tabcolsep]}l}{\textbf{Joint success (All)}} & 17 & 68 & 2.9 & \multicolumn{1}{>{\columncolor{TCrow}[\tabcolsep][0pt]}r@{}}{\textbf{39.7}} \\
\bottomrule
\end{tabular}
\captionof{table}{\textbf{Real-video event-then-wait breakdown} (\%, $\uparrow$). Delay groups contain distinct events; language, frame-rate, and decomposition rows cover all 17 events (68 views). In the conditional row, 42/47 denotes detected views for \ft (42) and \method (47).}
\label{tab:supp-rv}
\end{minipage}

\begin{table*}[tp]
\centering\footnotesize
\setlength{\tabcolsep}{3.5pt}
\begin{tabular}{@{}lrrrrrrr>{\columncolor{TCrow}[\tabcolsep][\tabcolsep]}r>{\columncolor{TCrow}[\tabcolsep][0pt]}r@{}}
\toprule
 & & \multicolumn{2}{c}{\textbf{\base}} & \multicolumn{2}{c}{\textbf{\rft}} & \multicolumn{2}{c}{\textbf{\ft}} & \multicolumn{2}{>{\columncolor{TCrow}[\tabcolsep][0pt]}c@{}}{\textbf{\method}} \\
\cmidrule(lr){3-4}\cmidrule(lr){5-6}\cmidrule(lr){7-8}\cmidrule(l){9-10}
\textbf{Task} & \textbf{$n$/fps} & 1\,fps & 2\,fps & 1\,fps & 2\,fps & 1\,fps & 2\,fps & \multicolumn{1}{>{\columncolor{TCrow}[\tabcolsep][\tabcolsep]}r}{1\,fps} & \multicolumn{1}{>{\columncolor{TCrow}[\tabcolsep][0pt]}r@{}}{2\,fps} \\
\midrule
\multicolumn{10}{@{}l}{\textsc{Telling time}} \\
\quad Since start & 116 & 64.7 & 63.8 & 66.4 & 69.0 & 100.0 & 99.1 & 99.1 & 100.0 \\
\quad Since last query & 116 & 5.2 & 4.3 & 5.2 & 5.2 & 100.0 & 100.0 & 100.0 & 100.0 \\
\quad Elapsed bin & 114 & 72.0 & 71.4 & 77.1 & 75.7 & 100.0 & 100.0 & 99.1 & 99.1 \\
\addlinespace[2pt]
\multicolumn{10}{@{}l}{\textsc{Timing events}} \\
\quad Since event end & 116 & 0.0 & 0.0 & 0.9 & 0.9 & 80.2 & 56.9 & 62.1 & 48.3 \\
\quad Duration bin & 114 & 39.8 & 35.0 & 35.2 & 39.3 & 84.2 & 84.3 & 82.8 & 83.0 \\
\addlinespace[2pt]
\multicolumn{10}{@{}l}{\textsc{Acting on beats}} \\
\quad Periodic count & 116 & 0.0 & 0.0 & 0.0 & 0.0 & 99.1 & 94.8 & 99.1 & 100.0 \\
\quad Countdown & 116 & 0.0 & 0.0 & 0.0 & 0.0 & 99.1 & 100.0 & 100.0 & 100.0 \\
\addlinespace[2pt]
\multicolumn{10}{@{}l}{\textsc{Acting at computed times}} \\
\quad Reminder & 116 & 0.0 & 0.0 & 0.9 & 1.7 & 30.2 & 4.3 & 100.0 & 100.0 \\
\quad Arithmetic sched. & 115 & 0.0 & 0.0 & 0.0 & 0.0 & 80.0 & 59.1 & 100.0 & 100.0 \\
\quad Geometric sched. & 108 & 0.0 & 0.0 & 0.0 & 0.0 & 38.0 & 5.6 & 94.4 & 95.4 \\
\quad Listed sched. & 116 & 0.0 & 0.0 & 0.0 & 0.0 & 2.6 & 0.9 & 98.3 & 96.6 \\
\quad Two deadlines & 116 & 0.0 & 0.0 & 0.0 & 0.0 & 27.6 & 9.5 & 100.0 & 100.0 \\
\addlinespace[2pt]
\multicolumn{10}{@{}l}{\textsc{Revising}} \\
\quad Revision & 116 & 0.0 & 0.9 & 1.7 & 0.0 & 82.8 & 38.8 & 99.1 & 100.0 \\
\bottomrule
\end{tabular}

\caption{\textbf{Main-set results by frame rate} (exact timing, \% $\uparrow$; 2,990 items total across 1 and 2\,fps). \ft degrades steeply when moving from 1\,fps to 2\,fps across computed-time and revision tasks, whereas \method stays at 94.4--100.0\%.}
\label{tab:supp-perfps}
\end{table*}

\begin{table*}[tp]
\centering\footnotesize
\setlength{\tabcolsep}{4pt}
\begin{tabular}{@{}lrrrrrr>{\columncolor{TCrow}[\tabcolsep][\tabcolsep]}r>{\columncolor{TCrow}[\tabcolsep][0pt]}r@{}}
\toprule
 & \multicolumn{2}{c}{\textbf{\base}} & \multicolumn{2}{c}{\textbf{\rft}} & \multicolumn{2}{c}{\textbf{\ft}} & \multicolumn{2}{>{\columncolor{TCrow}[\tabcolsep][0pt]}c@{}}{\textbf{\method}} \\
\cmidrule(lr){2-3}\cmidrule(lr){4-5}\cmidrule(lr){6-7}\cmidrule(l){8-9}
\textbf{Task} & exact & tol. & exact & tol. & exact & tol. & \multicolumn{1}{>{\columncolor{TCrow}[\tabcolsep][\tabcolsep]}r}{exact} & \multicolumn{1}{>{\columncolor{TCrow}[\tabcolsep][0pt]}r@{}}{tol.} \\
\midrule
\multicolumn{9}{@{}l}{\textsc{Telling time}} \\
\quad Since start & 64.2 & 64.2 & 67.7 & 67.7 & 99.6 & 100.0 & 99.6 & 100.0 \\
\quad Since last query & 4.7 & 12.1 & 5.2 & 12.9 & 100.0 & 100.0 & 100.0 & 100.0 \\
\quad Elapsed bin & 71.7 & 71.7 & 76.4 & 76.4 & 100.0 & 100.0 & 99.1 & 99.1 \\
\addlinespace[2pt]
\multicolumn{9}{@{}l}{\textsc{Timing events}} \\
\quad Since event end & 0.0 & 5.6 & 0.9 & 6.0 & 68.5 & 96.6 & 55.2 & 94.0 \\
\quad Duration bin & 37.4 & 37.4 & 37.2 & 37.2 & 84.2 & 84.2 & 82.9 & 82.9 \\
\addlinespace[2pt]
\multicolumn{9}{@{}l}{\textsc{Acting on beats}} \\
\quad Periodic count & 0.0 & 19.3 & 0.0 & 27.1 & 97.0 & 98.6 & 99.6 & 100.0 \\
\quad Countdown & 0.0 & 0.0 & 0.0 & 0.0 & 99.6 & 99.6 & 100.0 & 100.0 \\
\addlinespace[2pt]
\multicolumn{9}{@{}l}{\textsc{Acting at computed times}} \\
\quad Reminder & 0.0 & 1.7 & 1.3 & 4.7 & 17.2 & 34.5 & 100.0 & 100.0 \\
\quad Arithmetic sched. & 0.0 & 0.0 & 0.0 & 0.0 & 69.6 & 86.5 & 100.0 & 100.0 \\
\quad Geometric sched. & 0.0 & 0.0 & 0.0 & 0.0 & 21.8 & 43.5 & 94.9 & 94.9 \\
\quad Listed sched. & 0.0 & 0.0 & 0.0 & 0.0 & 1.7 & 4.3 & 97.4 & 97.8 \\
\quad Two deadlines & 0.0 & 0.9 & 0.0 & 0.9 & 18.5 & 38.4 & 100.0 & 100.0 \\
\addlinespace[2pt]
\multicolumn{9}{@{}l}{\textsc{Revising}} \\
\quad Revision & 0.4 & 1.3 & 0.9 & 1.3 & 60.8 & 87.5 & 99.6 & 100.0 \\
\bottomrule
\end{tabular}

\caption{\textbf{Exact vs.\ tolerant timing on the main set} (\% $\uparrow$, mean of 1 and 2\,fps). For Periodic count, exact is anchored strict execution and tolerant is phase-free beat F1 (best-phase offset $\phi$ maximizing F1).}
\label{tab:supp-tolerant}
\end{table*}

\begin{table*}[tp]
\centering\scriptsize
\setlength{\tabcolsep}{4pt}
\begin{tabular}{@{}lrrrrrr>{\columncolor{TCrow}[\tabcolsep][\tabcolsep]}r>{\columncolor{TCrow}[\tabcolsep][0pt]}r@{}}
\toprule
 & \multicolumn{2}{c}{\textbf{\base}} & \multicolumn{2}{c}{\textbf{\rft}} & \multicolumn{2}{c}{\textbf{\ft}} & \multicolumn{2}{>{\columncolor{TCrow}[\tabcolsep][0pt]}c@{}}{\textbf{\method}} \\
\cmidrule(lr){2-3}\cmidrule(lr){4-5}\cmidrule(lr){6-7}\cmidrule(l){8-9}
\textbf{Task} & EN & ZH & EN & ZH & EN & ZH & \multicolumn{1}{>{\columncolor{TCrow}[\tabcolsep][\tabcolsep]}r}{EN} & \multicolumn{1}{>{\columncolor{TCrow}[\tabcolsep][0pt]}r@{}}{ZH} \\
\midrule
\multicolumn{9}{@{}l}{\textsc{Telling time}} \\
\quad Since start & 76.7 & 51.8 & 68.9 & 66.4 & 99.2 & 100.0 & 99.2 & 100.0 \\
\quad Since last query & 6.1 & 3.4 & 7.8 & 2.5 & 100.0 & 100.0 & 100.0 & 100.0 \\
\quad Elapsed bin & 83.7 & 62.5 & 79.0 & 78.0 & 100.0 & 100.0 & 100.0 & 98.7 \\
\addlinespace[2pt]
\multicolumn{9}{@{}l}{\textsc{Timing events}} \\
\quad Since event end & 0.0 & 0.0 & 0.8 & 0.8 & 72.4 & 64.7 & 55.2 & 55.1 \\
\quad Duration bin & 42.9 & 30.6 & 44.4 & 27.8 & 89.2 & 78.3 & 89.8 & 74.9 \\
\addlinespace[2pt]
\multicolumn{9}{@{}l}{\textsc{Acting on beats}} \\
\quad Periodic count & 0.0 & 0.0 & 0.0 & 0.0 & 94.0 & 100.0 & 100.0 & 99.1 \\
\quad Countdown & 0.0 & 0.0 & 0.0 & 0.0 & 99.2 & 100.0 & 100.0 & 100.0 \\
\addlinespace[2pt]
\multicolumn{9}{@{}l}{\textsc{Acting at computed times}} \\
\quad Reminder & 0.0 & 0.0 & 0.8 & 1.7 & 22.5 & 12.1 & 100.0 & 100.0 \\
\quad Arithmetic sched. & 0.0 & 0.0 & 0.0 & 0.0 & 69.8 & 69.3 & 100.0 & 100.0 \\
\quad Geometric sched. & 0.0 & 0.0 & 0.0 & 0.0 & 20.3 & 23.2 & 93.5 & 96.3 \\
\quad Listed sched. & 0.0 & 0.0 & 0.0 & 0.0 & 2.5 & 0.8 & 99.2 & 95.7 \\
\quad Two deadlines & 0.0 & 0.0 & 0.0 & 0.0 & 13.8 & 23.3 & 100.0 & 100.0 \\
\addlinespace[2pt]
\multicolumn{9}{@{}l}{\textsc{Revising}} \\
\quad Revision & 0.0 & 0.8 & 0.8 & 0.8 & 54.3 & 67.2 & 99.2 & 100.0 \\
\bottomrule
\end{tabular}

\caption{\textbf{Bilingual (English vs.\ Chinese) main-set breakdown} (exact timing, \% $\uparrow$; mean of 1 and 2\,fps; 1,496 EN and 1,494 ZH items). \method achieves balanced near-ceiling performance in both languages across all action tiers. For the two macro-recall bin tasks (\emph{Elapsed bin}, \emph{Duration bin}), per-language macro recall is computed over unequal bin supports, so $(\text{EN}+\text{ZH})/2$ differs slightly from the pooled overall macro recall in \cref{tab:main}.}
\label{tab:supp-enzh}
\end{table*}

\begin{table*}[tp]
\centering\footnotesize
\setlength{\tabcolsep}{4.2pt}
\begin{tabular}[t]{@{}lrrrrrr@{}}
\toprule
\multicolumn{7}{@{}l}{\textbf{(a) Delay sweep} (60 items/delay, exact \% $\uparrow$)} \\
\midrule
\textbf{Model / context} & 5\,s & 10\,s & 20\,s & 40\,s & 80\,s & 160\,s \\
\midrule
\ft (neutral) & 55.0 & 65.0 & 50.0 & 0.0 & 0.0 & 0.0 \\
\ft (given) & 71.7 & 60.0 & 81.7 & 51.7 & 86.7 & 75.0 \\
\method (neutral) & 48.3 & 56.7 & 41.7 & 11.7 & 0.0 & 0.0 \\
\rowcolor{TCrow}
\multicolumn{1}{@{}>{\columncolor{TCrow}[0pt][\tabcolsep]}l}{\textbf{\method (given)}} & \textbf{100.0} & \textbf{80.0} & \textbf{100.0} & \textbf{100.0} & \textbf{100.0} & \multicolumn{1}{>{\columncolor{TCrow}[\tabcolsep][0pt]}r@{}}{\textbf{100.0}} \\
\bottomrule
\end{tabular}
\hfill
{\setlength{\tabcolsep}{14.5pt}%
\begin{tabular}[t]{@{}lrrrr@{}}
\toprule
\multicolumn{5}{@{}l}{\textbf{(b) Frame-rate shift} (38/rate, self-gen.\ \% $\uparrow$)} \\
\midrule
\textbf{Model} & 1\,fps & 2\,fps & 4\,fps & 8\,fps \\
\midrule
\ft & 89.5 & 55.3 & 0.0 & 0.0 \\
\rowcolor{TCrow}
\multicolumn{1}{@{}>{\columncolor{TCrow}[0pt][\tabcolsep]}l}{\textbf{\method}} & \textbf{100.0} & \textbf{97.4} & \textbf{94.7} & \multicolumn{1}{>{\columncolor{TCrow}[\tabcolsep][0pt]}r@{}}{\textbf{71.1}} \\
\midrule
\multicolumn{5}{@{}l}{\textcolor{inkgray}{\textit{4 \& 8\,fps paired diff.:} $+82.9$ [69.7, 93.4] ($n{=}76$)}} \\
\multicolumn{5}{@{}l}{\textcolor{inkgray}{\textit{Frame-count $\Delta$ (1--8\,fps):} \ft $-0.053$; \method $+0.300$}} \\
\bottomrule
\end{tabular}}
\caption{\textbf{Numerical results for robustness experiments} (\cref{fig:robust}a--b; strict execution \%, $\uparrow$). Frame-rate shift uses 38 reminder groups with delays $D\in[10,17]$\,s (request arrival $u\in[5,74]$\,s).}
\label{tab:supp-robust}
\end{table*}

\begin{table*}[tp]
\centering\scriptsize
\setlength{\tabcolsep}{4.5pt}
\begin{tabular}{@{}lrrrr>{\columncolor{TCrow}[\tabcolsep][\tabcolsep]}r>{\columncolor{TCrow}[\tabcolsep][\tabcolsep]}r>{\columncolor{TCrow}[\tabcolsep][0pt]}r@{}}
\toprule
 & \textbf{\base} & \multicolumn{3}{c}{\textbf{\ft}} & \multicolumn{3}{>{\columncolor{TCrow}[\tabcolsep][0pt]}c@{}}{\textbf{\method}} \\
\cmidrule(lr){2-2}\cmidrule(lr){3-5}\cmidrule(l){6-8}
\textbf{Task} (80 items each; \% $\uparrow$) & given & self & neutral & given & \multicolumn{1}{>{\columncolor{TCrow}[\tabcolsep][\tabcolsep]}r}{self} & \multicolumn{1}{>{\columncolor{TCrow}[\tabcolsep][\tabcolsep]}r}{neutral} & \multicolumn{1}{>{\columncolor{TCrow}[\tabcolsep][0pt]}r@{}}{given} \\
\midrule
Reminder & 10.0 & 22.5 & 22.5 & 88.8 & 100.0 & 32.5 & 100.0 \\
Arithmetic sched. & 0.0 & 75.0 & 75.0 & 97.5 & 100.0 & 92.5 & 100.0 \\
Geometric sched. & 0.0 & 31.3 & 31.3 & 77.5 & 91.3 & 66.3 & 100.0 \\
Listed sched. & 0.0 & 3.8 & 3.8 & 83.8 & 98.8 & 28.8 & 98.8 \\
Two deadlines & 2.5 & 21.3 & 21.3 & 86.3 & 100.0 & 41.3 & 100.0 \\
Revision$^\dagger$ & 8.8 & 63.8 & 63.8 & 58.8 & 100.0 & 100.0 & 100.0 \\
\midrule
\textbf{All (480 items)} & \textbf{3.5} & \textbf{36.3} & \textbf{36.3} & \textbf{82.1} & \textbf{98.3} & \textbf{60.2} & \textbf{99.8} \\
\bottomrule
\end{tabular}
\caption{\textbf{Per-task commitment swap} (\cref{fig:mechanism}a; exact strict execution \%, $\uparrow$, mean of 1 and 2\,fps; 40 items/task/fps). $^\dagger$Only the initial request acknowledgment is swapped; on multi-action schedules and Revision, \method can still write commitments on later turns. \ft \emph{self} equals \emph{neutral} on all 480/480 items because \ft generates neutral acknowledgments on every item. \base with a neutral acknowledgment scores 1.0\% overall.}
\label{tab:supp-swap}
\end{table*}

\begin{table*}[tp]
\centering\footnotesize
\setlength{\tabcolsep}{5pt}
\begin{tabular}{@{}lccccccccc@{}}
\toprule
 & \multicolumn{4}{c}{\textbf{Shifted-target hits} (\% $\uparrow$, \cref{fig:mechanism}b)} & & \multicolumn{4}{c}{\textbf{Exact complete shift following} (\% $\uparrow$)} \\
\cmidrule(lr){2-5}\cmidrule(l){7-10}
\textbf{Model} & $-5$\,s & $-3$\,s & $+3$\,s & $+5$\,s & & $-5$\,s & $-3$\,s & $+3$\,s & $+5$\,s \\
\midrule
\ft & \makecell[c]{24.6\\[-1pt]\scriptsize[22.1, 27.5]} & \makecell[c]{27.9\\[-1pt]\scriptsize[25.4, 30.8]} & \makecell[c]{29.6\\[-1pt]\scriptsize[26.3, 32.5]} & \makecell[c]{31.3\\[-1pt]\scriptsize[28.8, 33.8]} & & \makecell[c]{0.0\\[-1pt]\scriptsize[0.0, 0.0]} & \makecell[c]{0.0\\[-1pt]\scriptsize[0.0, 0.0]} & \makecell[c]{0.0\\[-1pt]\scriptsize[0.0, 0.0]} & \makecell[c]{0.0\\[-1pt]\scriptsize[0.0, 0.0]} \\
\addlinespace[2pt]
\rowcolor{TCrow}
\multicolumn{1}{@{}>{\columncolor{TCrow}[0pt][\tabcolsep]}l}{\textbf{\method}} & \makecell[c]{\textbf{94.6}\\[-1pt]\scriptsize[90.0, 98.8]} & \makecell[c]{\textbf{63.8}\\[-1pt]\scriptsize[53.8, 74.6]} & \makecell[c]{\textbf{95.4}\\[-1pt]\scriptsize[90.4, 99.2]} & \makecell[c]{\textbf{100.0}\\[-1pt]\scriptsize[100.0, 100.0]} & & \makecell[c]{\textbf{85.0}\\[-1pt]\scriptsize[76.7, 93.3]} & \makecell[c]{\textbf{41.7}\\[-1pt]\scriptsize[26.7, 58.3]} & \makecell[c]{\textbf{70.0}\\[-1pt]\scriptsize[58.3, 81.7]} & \multicolumn{1}{>{\columncolor{TCrow}[\tabcolsep][0pt]}c@{}}{\makecell[c]{\textbf{81.7}\\[-1pt]\scriptsize[73.3, 90.0]}} \\
\bottomrule
\end{tabular}
\caption{\textbf{Commitment shift details} ($n{=}60$ Listed-schedule items per dose; 95\% parent-video bootstrap CIs). First-action shift slope is 0.92 [0.89, 0.95] for \method vs.\ 0.51 [0.50, 0.51] for \ft. On legitimate user revisions ($n{=}60$), \method succeeds on 96.7\% vs.\ 48.3\% for \ft ($+48.3$ points, 95\% CI [36.7, 58.3]; exact $58/60 - 29/60 = 48.33\%$).}
\label{tab:supp-shift}
\end{table*}

\end{document}